# SPECIFICATION-DRIVEN AI INTEGRATION FOR THE EDUCATIONAL COMPONENT LIFECYCLE: MAPPING SPEC-DRIVEN DEVELOPMENT TO AI-AGENT SKILLS FOR TEACHERS

**Dmytro Nochevnov**, PhD in Computer Science, Associate Professor
Cherkasy State Business College, Cherkasy, Ukraine
Department of Multimedia Information technology and Design;

ORCID: 0009-0008-2682-4960; e-mail: dmitry.ndp@gmail.com

**Abstract.** Teachers increasingly use AI agents to prepare syllabi, lectures, assignments, and assessment instruments, yet a general-purpose agent has no notion of the normative context of a course, treats heterogeneous artifacts alike, and regards a created file as finished work. Specification-driven development (SDD) gives software agents such discipline, but its concepts presuppose a software product. This paper maps SDD onto the life cycle of an educational component and presents edu-spec, a tool that equips a teacher's AI agent with a matching set of skills. The mapping replaces the user story, functional requirements, and acceptance criteria by the educational need, implementation requirements, and conformance criteria; treats a coherent body of work as an edition; distinguishes inherited programme learning outcomes from detailed component outcomes defined in a specification; and introduces a semester-sensitive Educational Component Profile as mandatory context. The skills model separates infrastructure-level Core Skills from methodological ("how to teach") and subject-area ("what to teach") skills and specializes artifact development by pedagogical function into six skills with distinct readiness criteria. Governance rests on normative primacy, academic freedom, proportional human oversight, and provenance. The reference implementation is a plugin of 15 skills for terminal AI agents. The approach was used on three college courses (six editions, August-November 2026): 36 educational needs were specified through 203 implementation requirements and 128 conformance criteria; 509 of 591 tasks were completed, and the remaining work stopped mainly at decisions reserved for the teacher; 66 artifacts were registered and 128 review records kept. Profile-driven analysis of one course kit revealed 48 discrepancies with authoritative sources, and an inspection of the plugin found 17 discrepancies with the concept, mostly residual software assumptions. The evidence is retrospective and comes from the author's own courses; time savings were not measured, and no effect on learning outcomes is claimed.

## 1 Introduction

Large language models have become an everyday instrument of teachers: they draft explanations, assignments, rubrics, and slides [1, 2], and multi-agent systems can generate whole sets of course materials [3, 4]. A newer class of tools, terminal AI agents, goes further: the agent works in a repository, reads and edits files, runs commands, and can be extended with reusable skills [5] and with connections to external systems through the Model Context Protocol [6]. A teacher can therefore delegate to an agent not a single text but a piece of work on a course.

Out of the box, however, such an agent is a poor colleague. It does not know which sources are authoritative for a course: legislation, the educational programme, the curriculum, and the approved syllabus [7]. It fills gaps with plausible assumptions, although a credit volume or a form of semester control must be taken from an official document and not invented. It treats a syllabus, a lecture, and an examination paper as the same kind of text, although their criteria of readiness differ fundamentally. It reports success when a file has been created, not when the material can be used in class. And it has no stable representation of the author's pedagogical decisions, so each session risks normalizing the course to a generic template. The result is a quality problem, an academic integrity problem, and, where assessment is concerned, a problem of accountability [8, 9].

Software engineering has faced the same problem with coding agents and answered it with specification-driven development (SDD): the intent is written down as a specification before work starts, the specification is turned into a plan and tasks, and the agent executes tasks against explicit acceptance conditions. Spec Kit [10] packages this process as a set of agent commands. Its vocabulary (user stories, functional requirements, a technical stack, tests) nevertheless presupposes a software product. An educational component is a different object: it lives inside a hierarchy of normative documents, its target characteristics include learning outcomes and their alignment with teaching and assessment [11, 12], its artifacts are stored in office suites and learning management systems, and consequential decisions about it belong to a person with professional and legal responsibility.

The research object of this paper is the integration of generative AI agents into the development and maintenance of an educational component, understood as a course or module of an educational programme. The research subject is the mapping of the concepts, process, and tooling of specification-driven development onto that life cycle. The objective is to develop an approach, and a tool that implements it, which allow a teacher to work with an AI agent through a correct set of skills while the teacher remains the author and decision maker.

The paper answers three research questions.

*Research Question 1 (RQ1)*. Which concepts of specification-driven development transfer to the educational component unchanged, which require domain adaptation, and which new constraints arise?

*Research Question 2 (RQ2)*. What set and granularity of agent skills covers the life cycle of an educational component and its heterogeneous artifacts?

*Research Question 3 (RQ3)*. Which governance mechanisms keep the use of the agent subordinate to authoritative sources, the author's pedagogical vision, and human responsibility?

The contributions are:

(i) a conceptual mapping of SDD onto the educational component: the object of specification, a terminology with the educational need, the edition, and conformance criteria, two levels of learning outcomes, and the Educational Component Profile;

(ii) a skills model with infrastructure, methodological, subject-area, and combined skills, a granularity rule, and six specializations of artifact development;

(iii) a set of governance principles with levels of AI integration depth and proportional human oversight;

(iv) the reference implementation edu-spec, a plugin of 15 skills;

(v) an evaluation that includes a transfer analysis, a profile-driven clarification of a real syllabus, an inspection of the implementation against the concept, and a retrospective analysis of the use of the approach on three courses.

The approach does not change the normative structure of the educational process and makes no claim about learning outcomes of students.

## 2 Related work

### *2.1 Generative AI for course materials*

Reviews of language models in education describe opportunities for content generation and personalization together with risks of inaccuracy, over-reliance, and weak accountability [1, 2]; fluent but unsupported output is a documented property of generative models [13]. Instructional Agents [3] demonstrates multi-agent generation of course materials with different modes of human involvement, and the system in [4] produces SCORM courses from enterprise documents with multi-agent retrieval-augmented generation. The preprint [14] studies how the learning sciences can inform agents acting as learning designers, and the review in [15] discusses architectures for educational content and the difference between agent interaction and predefined pipelines. These works automate the production of materials. The present paper addresses a complementary question: how the work of one teacher with a general-purpose agent can be governed over the whole life cycle of a course, within the normative framework of an institution.

### *2.2 Specification-driven development and agent skills*

Surveys of language models in software engineering report that generation tasks dominate and that process control around the model is a central difficulty [16]. Agent frameworks structure collaboration through conversation [17] or through role-based procedures that exchange structured documents [18]. SDD moves the structure into persistent artifacts: Spec Kit [10] defines a constitution of project principles, a specification per feature, a plan, a task list, and commands that create, clarify, analyze, and implement them. Agent skills [5] are a packaging format in which a directory with an instruction file describes a reusable behavior that the agent loads when relevant; plugins and marketplaces distribute sets of skills; the Model Context Protocol [6] standardizes access to external tools. Together these mechanisms make it possible to deliver a domain-specific working method to an agent. To the author's knowledge, their systematic adaptation to the life cycle of a course has not been described.

### *2.3 Requirements, traceability, and alignment in education*

The adapted concepts have established counterparts. Requirements engineering distinguishes stakeholder needs from verifiable requirements [19], and the user story is a compact form of a stakeholder need [20]. Requirements traceability, the ability to follow a requirement forward and backward, has been studied since the 1990s [21, 22]. In higher education, constructive alignment requires that teaching activities and assessment be consistent with intended learning outcomes [11]; the European standards for quality assurance and the ECTS framework make learning outcomes, workload, and periodic review of programmes normative categories [12, 23]. W3C PROV [24] offers a general vocabulary for provenance. The approach combines these lines: an educational specification is an instrument of traceable alignment that is operated by an agent and governed by a teacher.

## 3 Research method

The study follows the design science paradigm [25, 26]: a problem is identified, an artifact is designed, its use is demonstrated, and it is evaluated.

Two artifacts were designed:

1) a conceptual model, and
2) instantiation of conceptual model, the edu-spec plugin [27] .

The normative basis of the model is the Law of Ukraine "On Higher Education" [7] and the local regulations of the author's institution on the development of educational programmes and syllabi; portability to the European Higher Education Area is considered through [9, 12, 23]. Engineering terms such as skill, specification, and artifact remain technical terms of the approach and do not claim the status of normative categories.

The evaluation in this paper has four parts (Section 8):

1. A transfer analysis that classifies the elements of Spec Kit as kept, adapted, or added (RQ1);
2. A demonstration of profile-driven clarification on a real syllabus (RQ1, RQ3);
3. An inspection of the implementation against the concept (RQ2); and
4. A retrospective analysis of the repositories of three courses on which the approach was used (RQ1-RQ3).

The last part is an analysis of work products in the sense of case study research [28]: the specifications, task lists, checklists, registries, review records, and commit histories of the course repositories were mined with a script, and the published folders of the courses were inspected. Gradebooks and works of students were not opened. A controlled comparison with other ways of working has not yet been carried out.

## 4 Mapping specification-driven development to the educational component

### *4.1 Central thesis and normative hierarchy*

The approach does not change the normative structure of the educational process and defines no life cycle of its own. It overlays AI tooling on the processes of development, delivery, monitoring, review, and update of an educational programme and of the documents of its components that are established by law and by the institution. It adds a managed contour of specifications, skills, versions, context, and traceability that is used by the teacher for authorial design and development of the component. Git, the agent, Spec Kit, plugins, and protocol connectors are an instrumental environment and not a subject of educational activity.

The authority of sources is ordered:

(1) legislation, educational and professional standards;

(2) the educational programme;

(3) the curriculum and the matrices that relate components to competences and programme learning outcomes;

(4) the work programme or syllabus of the component;

(5) teaching and learning materials of the current academic year;

(6) delivery in the forms of the educational process and assessment;

(7) results, feedback, and monitoring as grounds for review.

Specifications are not a new level of this hierarchy. Each is a managed projection of the relevant needs, requirements, and decisions for one body of work, and it creates no normative requirements of its own.

No monolithic "specification of the course" is created. The formal identity of a course is given by its syllabus. Flexible governing principles and the author's invariants are recorded in a separate project file, constitution.md, which complements the syllabus and never replaces or restates it.

Significant work is planned as separate specifications, one per edition.

### *4.2 Object of specification*

In software SDD a specification describes what the software result must be. In the educational adaptation the object is wider: an edition defines target characteristics of the educational component itself and of its delivery in the educational process, not only the target state of documents. Table 1 summarizes the correspondence. Its consequence is a different notion of completeness: an educational specification is complete when the normative, programme, organizational, and methodological context is sufficient for correct realization, and not merely when the final artifact is described. Some characteristics are inherited and act as constraints; others are created or changed deliberately by the teacher within the edition, and a specification must tell the two apart.

**Table 1.** Software and educational specification-driven development

| Aspect | Software SDD | Educational component |
| --- | --- | --- |
| Object of specification | Software product, system, or feature | Educational component together with relevant characteristics of its delivery |
| Target state | Behavior, functions, quality properties, constraints | Content, learning outcomes, organizational and methodological characteristics, documents and materials |
| Needs | User story | Educational need of a learner, teacher, or another participant |
| Constraints | Technological, architectural, security, regulatory | Legislative, programme, institutional, methodological; academic freedom; authorial pedagogical vision |
| Scenarios and special cases | Use scenarios, erroneous and boundary states | Delivery scenarios, differences between semesters, alternative correct solutions, atypical situations |
| Verification of the result | Acceptance criteria, automated tests | Conformance criteria of the edition; distinct from criteria for assessing learners |
| Result artifacts | Code, configuration, documentation, builds | Syllabus, guidelines, assignments, assessment criteria, materials, LMS structures, skills |
| Evidence from operation | Tests, metrics, logs, monitoring | Assessment results, feedback, monitoring, review, permitted LMS data |
| Levels of outcomes | Not applicable | Inherited programme outcomes and detailed component outcomes |

### *4.3 Terminology*

Terms of software engineering are adapted to educational activity as a domain convention, not as a translation (Table 2, Figure 1). An educational need states who needs a result or capability, what is needed, and what educational, methodological, or organizational value it has; it is neither a task nor a learning outcome. Implementation requirements are verifiable statements of what an edition must provide. Conformance criteria decide whether the result of an edition meets the needs and requirements; the term is deliberately different from assessment criteria, which apply to the work of learners. An edition is a named, coherent body of work that creates, updates, or modifies the component or its artifacts; a version is a fixed, published state of the component, and several editions may enter one version.

**Table 2.** Canonical mapping of terms

| SDD / Spec Kit term | Domain term | Identifier or location |
| --- | --- | --- |
| User Story | Educational Need | EN1, EN2, ... in specification.md |
| Functional Requirements | Implementation Requirements | IR-001, ... |
| Edge Cases | Special cases | Section of the specification |
| Acceptance Criteria | Conformance Criteria | CC-001, ... traced to EN and IR |
| Epic / Feature / Enhancement | Edition | Directory specs/NNN-short-name/ |
| Task | Task | T001, ... in tasks.md |
| Version / Revision | Version | Published state; may include several editions |
| Constitution | Governing principles of the component | .specify/memory/constitution.md |

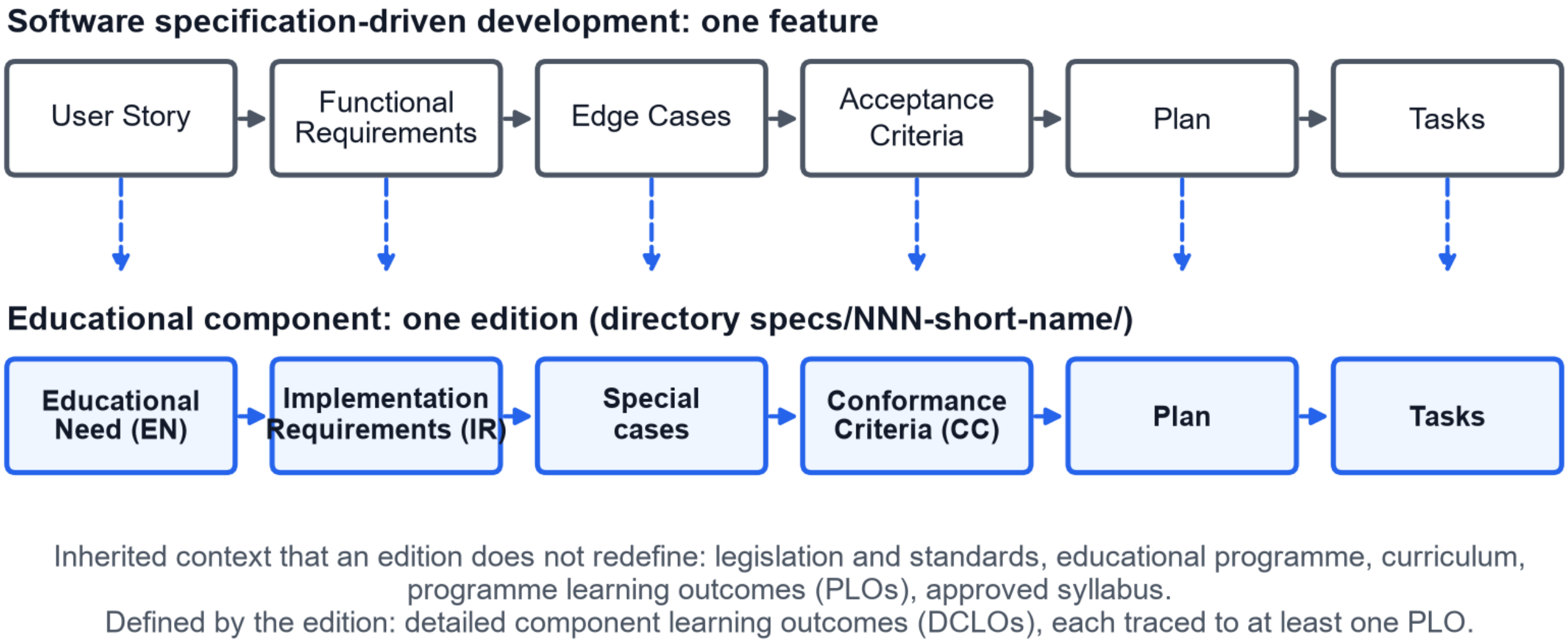

**Fig. 1.** Mapping of the specification chain of software SDD onto an edition of an educational component

### *4.4 Two levels of learning outcomes*

The model distinguishes two levels that must never be merged into one list. Programme learning outcomes (PLOs) are defined by the educational programme and are inherited as authoritative context: an edition does not redefine them but states which of them the component supports. Detailed component learning outcomes (DCLOs) are defined at the level of a specification: they operationalize the related PLOs for particular content, activities, and assessment and are concrete enough to design artifacts and to establish evidence of achievement. One PLO may be detailed by several DCLOs, and every DCLO is traced to at least one PLO; a DCLO may not silently create a new programme outcome. Statements about coverage are made at the level of PLOs. The canonical chain is: educational programme → PLOs → DCLOs → content and activities → assignments and assessment instruments → evidence of achievement → feedback and review.

### *4.5 Educational Component Profile*

Every edition is carried out in an unambiguously defined context. The Educational Component Profile is a structured representation of the characteristics that come from normative, programme, organizational, and local authoritative sources. It covers four groups: identification and programme context (institution, name and code, level, field, specialty, programme, form of study, language, mandatory or elective status); place in the curriculum and workload (year, semesters, credits and hours, forms of the educational process, types of classes, distribution of hours, form of control); outcomes, content, and assessment (competences, PLOs, content sequence, assessment system and criteria, DCLOs); and operational context (teacher, academic year, LMS, structural unit, teaching methods, policies, communication channels, recommended sources).

Three rules apply. The profile is semester-sensitive: if the form of control, the distribution of points, the types of classes, or the workload differ between semesters, they are recorded per semester. The rule of context completeness requires that, for each applicable characteristic, a specification contain a concrete value, an unambiguous reference to an authoritative source, or the mark "not applicable" with a justification. Finally, unknown or contradictory characteristics are not filled by the agent with assumptions: the value is obtained from a source, asked from the authorized person, or recorded as a gap. The profile is a technical representation and not a new normative document.

## 5 Skills model

### *5.1 Kinds of skills*

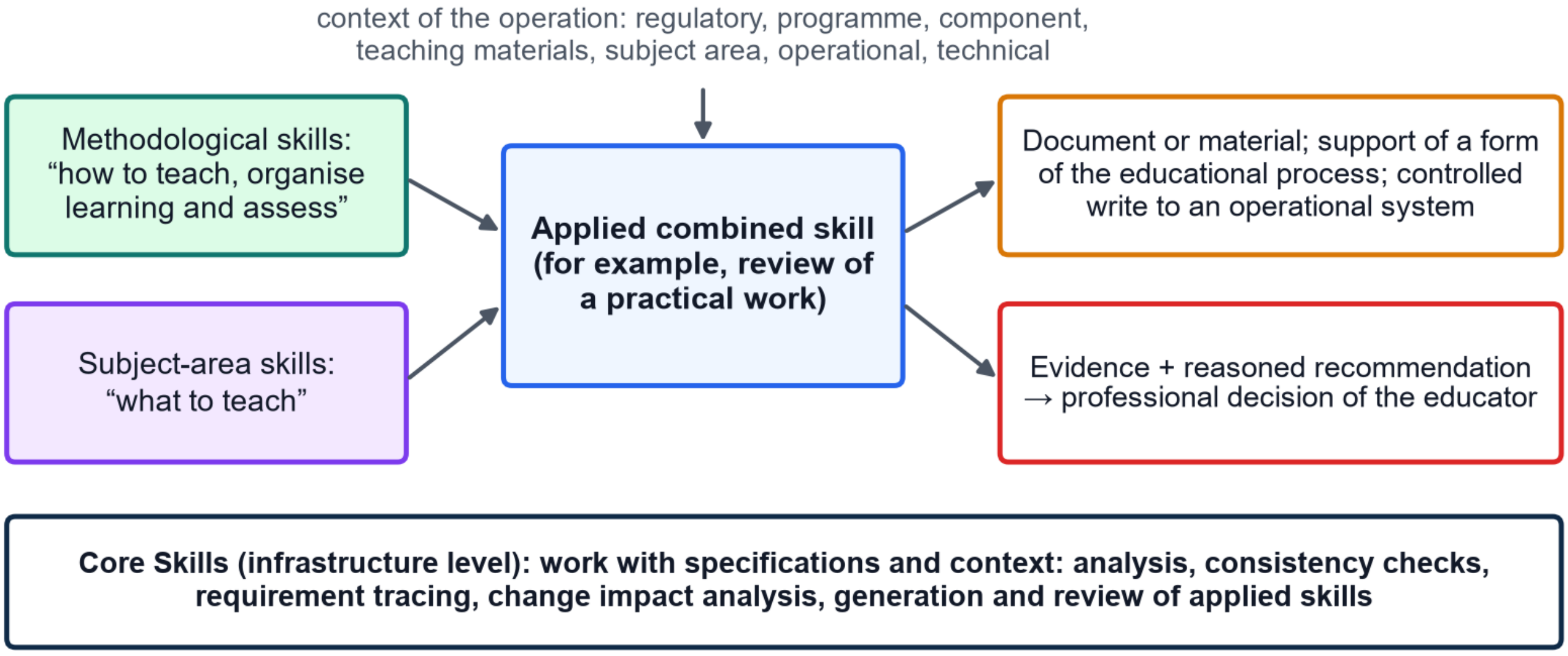

**Fig. 2.** Skills model: composition of an applied skill from methodological and subject-area components

Figure 2 shows the model. Core Skills form the infrastructure level: they work with specifications and context (analysis, comparison, consistency checks, requirement tracing, change impact analysis, generation and update of documents, creation of applied skills) and contain neither a teaching method nor subject content. Methodological skills operationalize "how to teach, organize learning, and assess": structuring of material, organization of classes and independent work, construction of assignments, application of assessment criteria, feedback. Subject-area skills operationalize "what to teach": objects of study, theory, methods and tools, professional tasks, typical errors, and signs of a correct result. An applied skill combines the two components for a repeated operation and receives the specifics of a case through context. The general formula is: normative and programme context + current educational artifacts + operational context + methodological component + subject-area component → applied skill → a document or material, support of a form of the educational process, or a controlled write to an operational system.

### *5.2 Context*

Context is the role of a source of information in a particular operation and not a class of entities: the same document may be the output of one skill and the input of another. For every operation context is identified as required, optional, or missing and is classified by the seven kinds of Table 3. The Educational Component Profile is required programme context for any edition.

**Table 3.** Kinds of context of a skill

| Kind | Examples |
| --- | --- |
| Regulatory | Laws, educational and professional standards, local regulations, academic integrity requirements |
| Programme | Educational programme, competences, PLOs, curriculum, correspondence matrices |
| Component | Work programme or syllabus, DCLOs, assessment system and criteria |
| Teaching and learning materials | Lecture notes, presentations, methodological guidelines, assignments, control materials |
| Subject area | Scientific and professional sources, industry standards, technologies, tools |
| Operational | Type of class, current topic, work of a learner, previous feedback, available environment |
| Technical | Versions of skills and specifications, configuration of AI tooling, provenance records |

### *5.3 Granularity and specialization by artifact type*

The granularity rule is: if behavior is duplicated, it is generalized in a shared skill; if only the context differs, the difference stays in the context; if the behavior or the criteria of readiness differ substantially, a separate skill is created. Applied to the development stage, the rule shows that a single universal "implement" command is insufficient, because types of educational artifacts differ in structure, pedagogical suitability, normative constraints, verification, accessibility, sources, and fairness. Development is therefore specialized by the pedagogical function of the artifact (Table 4). The basic "`develop`" skill is an orchestrator: it determines the artifact type of each task and passes execution to one specialization; a task that combines several types is a decomposition defect and is corrected before execution.

**Table 4.** Specializations of artifact development and their distinctive readiness requirements

| Skill | Class of artifact | Distinctive requirements |
| --- | --- | --- |
| `develop-course-document` | Formal document: work programme, syllabus | Priority of authoritative sources, structure set by the institution, limits of approval, separation of PLOs and DCLOs |
| `develop-lecture` | Lecture set: narrative, slides, speaker notes | Coherent narrative, fit to the planned duration, sufficiency of explanation, sources bound to claims and visuals, visual check |
| `develop-guided-activity` | Practical, seminar, or laboratory class | Common frame with an explicit mode; laboratory adds environment, data, and safety; seminar adds preparation and moderation |
| `develop-assignment` | Individual, group, case, or variant assignment | Complete learner-facing instructions, deliverables, integrity and AI rules; solvability and comparability of variants |
| `develop-assessment` | Rubric, test, control work, answer key | Blueprint, validity, fairness, coverage of DCLOs traced to PLOs, separation of learner instruments and restricted keys |
| `develop-study-aid` | Handout, worked example, resource catalogue | Accuracy, navigation, accessibility, tracing of claims and media to sources, licensing and attribution |

The six specializations are a technical routing and do not replace the normative classification of documents and class types: a practical class, a seminar, and a laboratory class remain different types of classes but are served by one skill with a mandatory explicit mode. File format is orthogonal to the type of artifact: a document, a slide deck, or an LMS resource defines the way of storage, not the pedagogical criteria of readiness. A new specialization is created only when a class of artifact appears whose criteria of readiness cannot be expressed by a mode or by the context of an existing one.

### *5.4 Skills that support assessment*

Assessment of the work of learners is a separate class of activity in which reuse of a skill must not mean full formalization of professional judgment. The aim of AI support is consistency, reproducibility, transparency, and justification of assessment and not automation of the grade. A reusable skill for reviewing practical works contains the method of review and no rules of a particular assignment: guidelines, the assignment, criteria, the submitted work, and subject knowledge are context of a particular run. The skill distinguishes three levels of requirements: mandatory constraints, which are checked with evidence; authorial methodological guidelines, which are used as orientation and not as a pass or fail checklist; and the space of professional judgment, where the skill describes the problem and its uncertainty and passes the decision to the teacher.

The output is organized around evidence: established facts, evidence for or against the achievement of outcomes with references to fragments of the work, identified problems and their possible significance, a recommended grade or range only where the criteria give sufficient grounds, feedback for the learner, and an explicit mark of uncertainty or of a conflict of requirements. Ambiguity is a regular result and not a failure of the skill, and the absence of access to evidence is reported as "not verified", never as non-compliance. Such runtime skills belong to the plugin of the particular course and are kept apart from the creation of assessment instruments by the Core plugin.

# 6 Governance principles

## *6.1 Principles*

1. Normative primacy and the specification-driven approach

Legislation, standards, the educational or educational-professional programme, the curriculum, the course work programme or syllabus, and local procedures take precedence over the engineering specification and AI outputs. The specification provides a machine-readable representation of requirements, their relationships, and changes to them. The official documents remain authoritative.

2. Academic freedom and the author's pedagogical vision

The teacher retains academic freedom, including the right to choose teaching methods and tools that support high-quality education. The author's pedagogical vision takes shape in the teacher's choices about the structure of the educational component, teaching methods, the nature of assignments, assessment, and feedback. These choices must be consistent with applicable requirements and approved learning outcomes.

3. Integration into existing practice

AI and agent skills support the teacher within existing procedures. Their introduction does not in itself warrant redesigning the normative and methodological framework. The need for human oversight and the form it takes depend on the risk, the nature of the operation, and the consequences of the AI output. Routine support operations need not each require manual approval.

4. Pedagogical responsibility and student-centred learning

The teacher retains responsibility for exercising professional judgement. Students remain autonomous and responsible participants in the educational process. AI support must preserve opportunities for independent learning and for students and teachers to work as partners. Decisions that may substantially affect a student's learning or assessment require appropriate human oversight.

5. Proportional human oversight

Human oversight is one mechanism for governing AI integration. Its form depends on the system's intended purpose, the risk involved, the degree of autonomy delegated to the AI, and the consequences of error. Oversight need not entail manual confirmation of every action a skill performs.

For routine support operations, a *human-on-the-loop* model may be appropriate. The teacher sets the limits of use, monitors outputs, checks selected cases, and can intervene to stop or correct the system's work. A decision with a direct and substantial effect on a student, such as a final assessment decision, may require a *human-in-the-loop* model. In that model, the decision can be finalised only with meaningful input from an authorised person.

The EU AI Act uses the broader legal term *human oversight*. Within this framework, *human-on-the-loop* and *human-in-the-loop* describe engineering approaches to implementing oversight and have no separate legal status. Ukrainian higher education legislation does not expressly define these technical terms. A risk-based approach is nevertheless consistent with academic freedom, the teacher's professional responsibility, and students' rights.

### 6. A life cycle governed by established procedures

The approach follows the procedures established by applicable regulations and the institution for developing, implementing, monitoring, reviewing, and updating educational or educational-professional programmes and the documents of an educational component. It introduces no separate life cycle.

### 7. Alignment of learning outcomes, teaching, and assessment

Teaching methods and learning activities must align with the detailed component learning outcomes (DCLOs). Assessment methods must provide appropriate evidence of their attainment. Each DCLO must be traceable to the corresponding programme learning outcomes (PLOs). Beyond generating text, skills must support and verify alignment at both levels.

### 8. Scalability

The base model must work across subject areas. Subject-area skills and the context supplied to them capture the requirements specific to each domain.

### 9. Flexibility

The approach must accommodate the educational or educational-professional programme, the course, the institution and its local rules, the maturity of the available materials, and the author's pedagogical vision.

### 10. Core Skill Specifications

A Core Skill Specification defines the skill's purpose, required and optional context, inputs, outputs, constraints, quality criteria, and verification rules. It leaves the choice of implementation open. Where a use case requires human oversight, the specification defines its mode and scope. A *human-on-the-loop* model provides for supervision, while a *human-in-the-loop* model establishes an explicit point at which a person must make a decision. The specification also states when ambiguous or high-risk cases must be escalated.

### 11. Implementation independence of skill specifications

Different AI tools, prompts, workflows, or plugins can implement the same skill specification.

### 12. Incremental development

The set of skills evolves in response to experience gained in practice, changes in the regulatory framework, and advances in AI tooling.

### 13. Traceability and change management

For each significant change, it must be possible to identify its source and rationale, the documents and materials it affects, and its implications for PLOs, DCLOs, teaching, and assessment. The change record must also identify any derivative materials that require review.

### 14. Skill reuse for recurring activities

Where practicable, a single skill should support repeated instances of the same learning or course preparation activity within an educational component. The context supplied to the skill captures the particulars of each instance.

### 15. Separation of methodological and subject-area elements

Applied skills bring together two independent elements. The methodological element determines how to teach, organise learning, and assess achievement. The subject-area element determines what to teach. Each can be reused independently and combined with the other as needed.

### 16. Skill granularity

Shared behaviour belongs in a common skill. Differences confined to context are represented in the context supplied to that skill. Substantial differences in behaviour or readiness criteria warrant a separate skill.

At the development stage, the pedagogical function of an educational artifact determines the choice of skill. File format and individual instances do not determine skill boundaries. Practical classes, seminars, and laboratory sessions are modes of a single guided-activity skill. Normative documents, lectures, assignments, assessment instruments, and learning resources each require a distinct development skill because their readiness criteria differ.

### 17. The dual role of documents and materials

A document or resource can be the output of one operation and required context for the next. For example, the development process produces a syllabus, which then serves as a source of requirements for teaching and learning materials. Similarly, guidelines prepared for a practical assignment can later provide context for reviewing a student's work.

## 18. Academic integrity and transparency in the use of AI

AI integration must comply with academic integrity requirements. Where necessary, the documents and materials of an educational component must state which uses of AI are permitted and which are prohibited. The provenance of AI-generated materials and skills must be sufficiently traceable.

An educational artifact created or substantively revised by an AI agent must carry the following disclosure at the bottom of its title page: "Prepared with the assistance of {AI}. The author has reviewed and edited the content." The placeholder {AI} is replaced with the name of the assistant that executed the skill and created or revised the content of the current version.

## 19. Versioning and provenance

Each skill has an explicit version. Where necessary, the version and its accompanying metadata must make it possible to identify the applicable specification, the instructions or prompt used, the key context and sources, the external authoritative artifact, and the AI assistants that contributed to the current version. Where human review was required or took place, the record must indicate whether it took place and, if so, its outcome. For artifacts stored outside the Git repository, including those held in Google Drive, Docs, or Slides, artifacts/registry.yaml provides the primary technical link between the edition specification and the authoritative artifact.

For the educational component itself, an *edition* organises a coherent body of work to create, update, or modify the component as a set of related tasks. A *version* identifies a specific state of the component that has been recorded and published. A single version may incorporate work from several editions.

## 20. Review of skills generated by Core Skills

Each skill generated or substantially modified by a Core Skill is reviewed for its purpose, constraints, quality, and conformance to its specification. The review also examines the risk that the skill may inadvertently alter the author's pedagogical vision.

## 21. Control over the depth of AI integration

The author determines the depth of AI integration and may vary it across documents, types of classes, and assessment activities. As more behaviour is delegated to skills, more of the author's pedagogical decisions must be made explicit to the system and verified. The mode of human oversight may vary accordingly, from selective checks under a *human-on-the-loop* model to explicit *human-in-the-loop* decision points for higher-risk cases.

## 22. The teacher's authorship of the design, specification, and development of the educational component

The teacher uses specification-driven tooling to manage the development of their own educational component. The teacher formulates and approves the governing principles, significant changes, requirements, and pedagogical decisions, and approves the resulting educational artifacts.

AI agents and supporting tools can record these decisions in the constitution, specification, plan, and tasks, analyse relationships among them, prepare changes, and display a diff for review. Authorship and professional responsibility remain with the teacher. The teacher should have to manage the engineering complexity of the implementation only where a pedagogical or organisational need justifies it.

### *6.2 Depth of AI integration*

The depth of integration is chosen by the author and may differ between documents, class types, and control activities (Table 5). The more behavior is delegated to skills, the more authorial decisions must be made available to the system and verified. A specification records the chosen level together with its justification.

**Table 5.** Indicative levels of depth of AI integration

| Level | Role of AI | Role of the teacher |
| --- | --- | --- |
| Minimal | Formatting, structuring, technical checks, search for inconsistencies | Directly defines content, methods, and decisions |
| Assistive | Generates variants, examples, drafts, and proposals | Selects, edits, approves, and bears responsibility |
| Context-adaptive | Systematically uses earlier authorial materials and local rules | Verifies and corrects the interpretation of authorial approaches |
| Formalized / deep | Applies approved authorial skills or explicit rules to repeated operations | Sets the limits of delegation, versions and approves rules, keeps final control |

### *6.3 Proportional human oversight*

Human oversight is one mechanism of governed integration and not a universal requirement to confirm every action manually. Its form is determined by the intended purpose, the risk, the autonomy of the AI, and the consequences of an error. For routine preparatory operations a human-on-the-loop mode is appropriate: the teacher sets the limits, observes results, checks selectively, and can intervene. For decisions with a direct and substantial effect on a learner, above all final grading, a human-in-the-loop mode is required: the decision is not completed without substantive participation of the authorized person. The construction "AI grades, the teacher formally approves" is weak oversight; the preferred architecture is "AI analyzes evidence and proposes, the teacher interprets the evidence and decides".

These engineering modes are ways of implementing the broader legal notion of human oversight. The EU Artificial Intelligence Act [9] lists among high-risk uses in education systems intended to evaluate learning outcomes, and requires effective oversight by persons with the necessary competence and authority. Table 6 relates several principles to its logic; the relation is a compliance-by-design layer and not a legal classification of any particular system, which depends on the deployment context.

**Table 6.** Selected principles of the approach and the logic of the EU AI Act [9]

| Principle | Relevance | Consequence for a skill specification |
| --- | --- | --- |
| Specification-driven approach | Classification by intended purpose; technical documentation and transparency (Art. 6, 11-13) | Record intended purpose, limits of use, risk rationale, and sources of requirements |
| Integration, not replacement | Preparatory or narrow procedural tasks may fall outside the high-risk class (Art. 6(3)) | Formulate low-risk skills as analysis, preparation, or recommendation, not as a final decision |
| Proportional human oversight | Effective oversight and the ability to disregard or override output (Art. 14; Annex III(3)) | Define the oversight mode, responsible role, evidence for the reviewer, override and escalation |
| Versioning and provenance | Record keeping and auditability (Art. 11-12) | Version skills, specifications, and tool configuration; re-assess risk when the purpose changes |
| Granularity of skills | Different intended purposes carry different risk profiles | Do not hide feedback generation, grading, and proctoring in one universal skill |
| Transparency of AI use | Information of affected persons; AI literacy (Art. 4, 50) | State the rules of AI use in course documents; define prerequisite competence of the user |

## 7 Reference implementation: the edu-spec plugin

### *7.1 Life cycle skills*

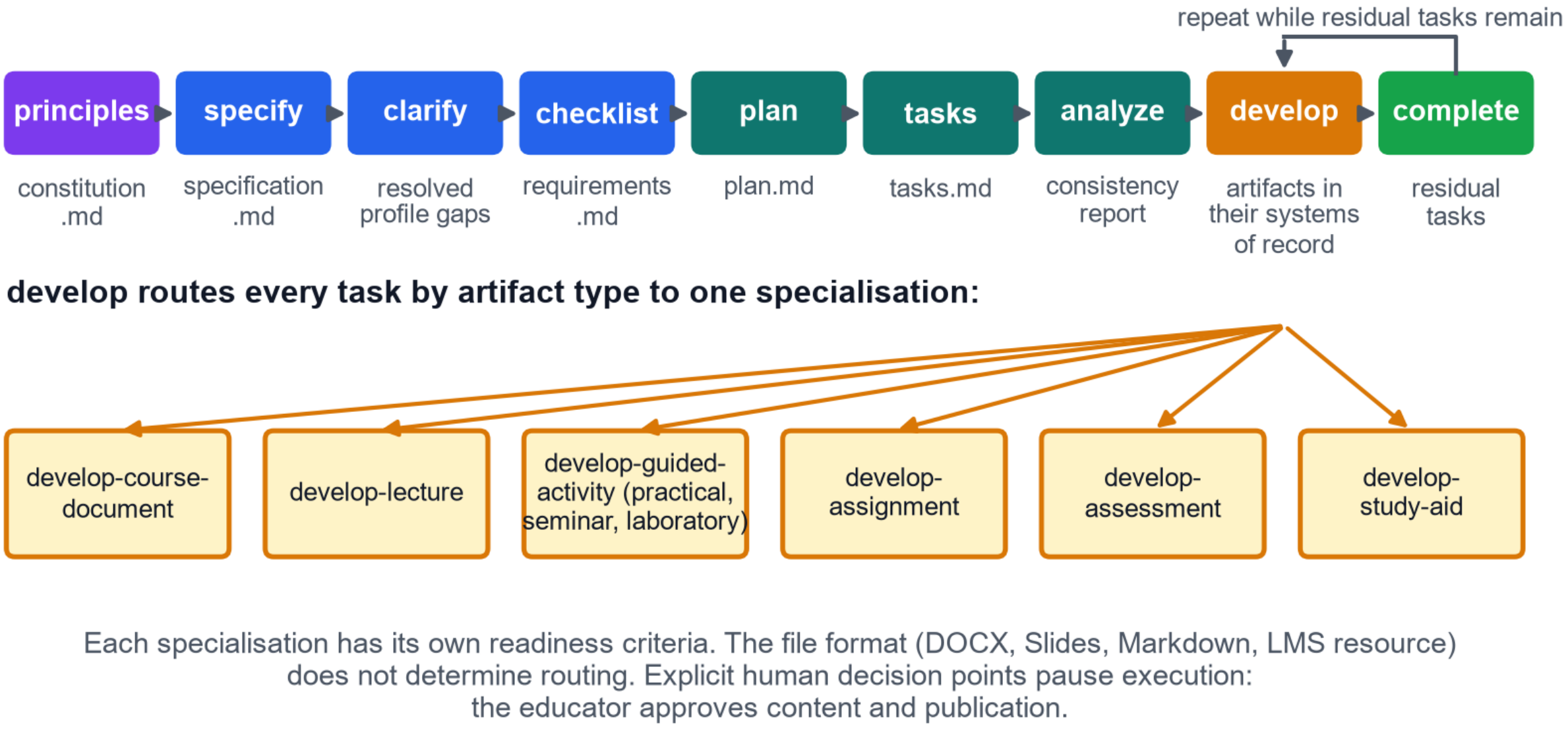

**Fig. 3.** Life cycle of an edition in edu-spec: nine skills and routing of development to six specializations

The plugin [27] contains 15 skills (Figure 3): nine steps of the life cycle of an edition and the six specializations of Table 4.

The skill "principles" records durable principles of the component in "constitution.md".

The skill "specify" creates the specification of an edition, organized around educational needs.

The skill "clarify" resolves material uncertainty before planning; its coverage scan is extended with the Educational Component Profile, it first tries to obtain inherited characteristics from authoritative context and asks the teacher only about values that cannot be determined reliably, about contradictions between sources, and about target characteristics of the edition.

The skill "checklist" maintains one cumulative checklist of requirement quality.

The skills "plan" and "tasks" define how the edition is carried out (artifacts, systems of record, traceability, decision points of the teacher) and order the tasks by dependency.

The skill "analyze" performs a read-only consistency analysis of the specification, plan, and tasks.

The skill "develop" orchestrates development, and "complete" compares finished artifacts with the specification and appends tasks for remaining gaps, which "develop" then executes.

## ***7.2 Architecture, repositories, and modes of use***

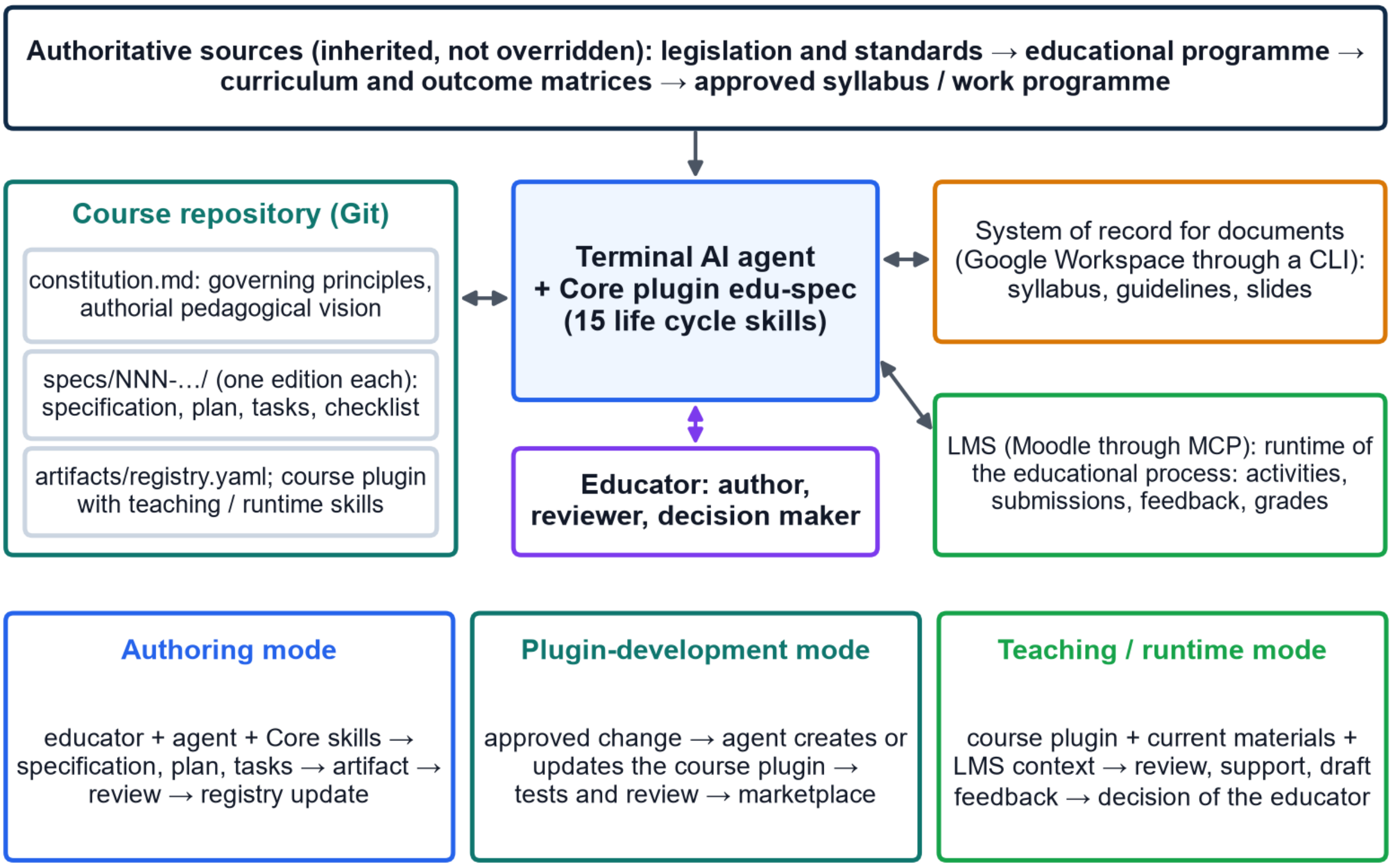

**Fig. 4.** Reference architecture: sources, course repository, agent with the Core plugin, external systems, and three modes of use

Figure 4 shows the reference architecture. A two-level topology of repositories and plugin marketplaces is used. The Core repository holds the framework-level skills, shared references, templates, and quality rules. Each course has its own repository with `constitution.md`, the directory `specs/` with one subdirectory per edition, the artifact registry, non-sensitive integration metadata, and a course plugin with skills whose behavior is specific to the discipline, for example review of practical works. The marketplace boundary is a governance boundary: the Core plugin does not accumulate subject rules or assessment criteria of particular courses, and the versions of the two plugins are reviewed and released independently.

Human-oriented documents may remain in an office suite, which then is their system of record, and the LMS is the operational layer of the educational process and a source of runtime context; neither replaces the syllabus, the constitution, or the specifications.

The agent is used in three modes that are kept distinct:

1) authoring, in which the teacher with the Core skills creates or updates specifications and artifacts;

2) plugin development, in which an approved change of repeated behavior is implemented in the course plugin and tested; and

3) teaching or runtime, in which the course plugin works with current materials and LMS context and prepares reviews or draft feedback for the teacher.

Course documents are accessed through a command-line interface to Google Workspace and Moodle is accessed through a web-service plugin that exposes allowed functions as protocol tools, with read and write capabilities separated.

### *7.3 Requirements for the agent and the teacher*

The approach is not tied to one product. An agent is suitable if it works in a local repository, reads and edits files, runs local commands, shows changes for approval, and supports skills, plugins, a plugin marketplace, the Model Context Protocol, and repository-level instructions; the support of a custom marketplace is the decisive requirement, since it is needed for controlled distribution of course plugins. The concept names three terminal agents that satisfied this combination. The examined version of the Core plugin ships manifests for one of them; the three course plugins already ship manifests and marketplace metadata for two agents with the same skill files.

Independent use requires technical competences of the teacher that the concept lists explicitly: work in a terminal and with a terminal agent, Git and a hosting service, Markdown, basic YAML and JSON, the life cycle of specifications, the structure of a course repository, skills, plugins and marketplaces, external integrations, handling of credentials, and elementary diagnosis. This is a real cost of the approach and is discussed in Section 9.

## 8 Demonstration and evaluation

### *8.1 Transfer analysis*

To answer the first research goal - the elements of Spec Kit were compared with their counterparts in the concept and the plugin and classified as kept, adapted, or added (Table 7). The process skeleton transferred without change, which confirms that the sequence from intent to tasks is not specific to software. Adaptation was needed wherever an element named its object, a participant, or a condition of acceptance. The added elements are all consequences of two properties of the domain that software SDD does not have: an external normative hierarchy, and results that live outside the repository and affect people.

**Table 7.** Transfer of Spec Kit elements to the educational adaptation

| Category | Element | Form in the educational adaptation |
| --- | --- | --- |
| Kept | Chain specification → plan → tasks → execution | Unchanged |
| Kept | One directory per unit of work; constitution file; flow-forward development | specs/NNN-short-name/; constitution.md; a new edition for significant later work |
| Kept | Commands specify, clarify, checklist, plan, tasks, analyze; extension hooks | Same names; hook keys retained for compatibility |
| Adapted | User story, functional requirements, acceptance criteria | Educational need, implementation requirements, conformance criteria |
| Adapted | Feature | Edition; several editions may form one version |
| Adapted | Commands constitution, implement, converge | principles, develop (orchestrator), complete |
| Adapted | Clarification with "informed guesses" | Guessing of normative and programme characteristics is prohibited; profile coverage scan added |
| Adapted | Several thematic checklists | One cumulative requirements checklist per edition |
| Added | -- | Normative hierarchy and authority of sources; Educational Component Profile, sensitive to semesters |
| Added | -- | Two levels of learning outcomes with mandatory tracing of DCLOs to PLOs |
| Added | -- | Six specializations of development with readiness criteria; readiness states of an artifact |
| Added | -- | Systems of record outside the repository and the artifact registry; read-back after external writes |
| Added | -- | Decision points of the teacher; AI disclosure; data of learners as runtime context only |
| Removed | Export of tasks to an issue tracker | Not transferred: tasks.md remains the single list of tasks |

## *8.2 Profile-driven clarification of a real syllabus*

The second demonstration applies the Educational Component Profile to the syllabus of the course CE101 "Databases and Software Engineering" of a bachelor programme in computer engineering: 6 ECTS credits, 180 hours (30 of lectures, 60 of practical classes, 90 of independent work), delivered in the third and fourth semesters. The profile was formed by structured extraction of 24 characteristics from the syllabus (Table 8).

**Table 8.** State of the profile characteristics extracted from the CE101 syllabus

| State | Number | Characteristics | Consequence for clarification |
|---|---|---|---|
| Determined | 17 | Name and code, level, field, specialty, programme, year, semesters, unit, language, LMS, teacher, competences and PLOs, volume, assessment scheme per semester, content, methods, policies | Not asked again; PLOs are used as inherited context |
| Partially determined | 1 | Workload: hours are not divided between the two semesters | Clarify if the edition depends on it |
| Contradictory | 2 | Type of classes (practical hours, but "laboratory works" in the methods); form of control ("credit" in the general field, but credit in semester 3 and examination in semester 4) | Record per semester; resolve the contradiction with the teacher |
| To be clarified | 4 | Form of study; mandatory or elective status; academic year; detailed component learning outcomes | Obtain from the programme or curriculum, otherwise ask; define DCLOs in the specification |

Seven of the 24 characteristics required action, and two of them are internal contradictions of an approved document that an unconstrained agent would have resolved silently by choosing one of the values. The example illustrates the two requirements placed on the profile: a component that spans several semesters must not be compressed to one form of control or one assessment scheme, and clarification must detect contradictions between parts of a source and not only missing fields. It also shows the working of the two-level model of outcomes: the syllabus lists programme outcomes but no detailed component outcomes, so for an edition that changes content, activities, or assessment the skill `clarify` asks the teacher to formulate DCLOs and their relation to PLOs before planning. The demonstration is a single case analyzed by the author and is not a measurement of the frequency of such defects.

### *8.3 Inspection of the implementation against the concept*

To examine how completely the plugin realizes the concept (RQ2), all 33 tracked files of the examined version (15 skill files, six templates, four helper scripts, two reference profiles, and manifests) were inspected against the concept and against one another; one finding was confirmed by running the helper scripts in a temporary course repository. The inspection was carried out with the assistance of an AI agent, as disclosed below. It found 17 discrepancies (Table 9).

**Table 9.** Discrepancies between the examined implementation and the concept

| Category | Number | Typical examples |
|---|---|---|
| Defects that break the documented workflow | 5 | The prerequisite check of checklist requires plan.md, although the checklist precedes planning; tasks appended by complete lack the artifact type and executor that develop requires; one checklist file serves both as a test of requirement quality and as the readiness gate |
| Contradictions between documents | 7 | The registry template uses the field source_epic and merges version with status, while the concept separates status, version, and source_edition; the place where DCLOs are defined differs between documents; the prohibition of guessing conflicts with an inherited instruction to make informed guesses |
| Residual software assumptions of the upstream tool | 4 | The plan template still asks for a programming language, storage, and a source tree; the execution skill mentions test-driven development and ignore files |
| Logical issue of a governance rule | 1 | The disclosure text states that the author reviewed the content, but it is inserted by the agent at generation time, before the review |

The distribution is informative for RQ1 as well. Eleven of the 17 discrepancies are either software assumptions that survived the adaptation or places where an adapted rule collides with an inherited one. They concentrate in the generic steps, whereas the six specializations, which were written for the domain, are internally consistent. The practical lesson is that adapting a specification-driven toolkit by editing its instructions leaves residue, and that an adaptation needs its own conformance check; the concept's principle of reflective review of generated skills applies to the Core skills themselves. Two specializations still contain content bound to the author's institution, which the plugin documentation acknowledges and which belongs in a course plugin.

### *8.4 Use on three courses*

The approach was used by the author on three courses of a professional college: "Databases" (CE143), "Java Programming" (CE141), and "Object-Oriented Design" (CE139). Each course has its own Git repository with a course plugin and a registry and a folder in Google Drive as the system of record for documents. The repositories contain 52 commits made between 16 August and 13 November 2026 and six editions, two per course (Table 10, Figure 5). The editions were carried out with an earlier naming of the same skills, before the renaming described in Section 7.1.

**Table 10.** Editions carried out on three courses (EN: educational needs; IR: implementation requirements; CC: conformance criteria)

| Edition | Subject of the edition | EN | IR | CC | Tasks done / total | Checklist done / total | State |
|---|---|---|---|---|---|---|---|
| DB-001 | Course restricted to databases: syllabus, lectures, four practical works, control | 4 | 35 | 10 | 65 / 83 | 74 / 91 | Published; 13 artifacts registered as published but incomplete |
| DB-002 | Return of a Java client of a database to the practical works | 4 | 27 | 13 | 14 / 73 | 19 / 19 | Draft; stopped at three decisions of the teacher |
| Java-001 | Modernization of the topics of the course | 7 | 28 | 25 | 91 / 93 | 53 / 54 | Carried out; submission of the syllabus pending |
| Java-002 | Restructuring of the practicum around an AI coding assistant | 8 | 51 | 30 | 107 / 110 | 35 / 40 | Carried out; final decision of the teacher pending |
| OOD-001 | Alignment of an updated kit with authoritative sources | 6 | 21 | 21 | 135 / 135 | 55 / 57 | Carried out and published |
| OOD-002 | Integration of simple design and specification-driven development | 7 | 41 | 29 | 97 / 97 | 45 / 49 | Carried out and published |
| Total | | 36 | 203 | 128 | 509 / 591 | 281 / 310 | |

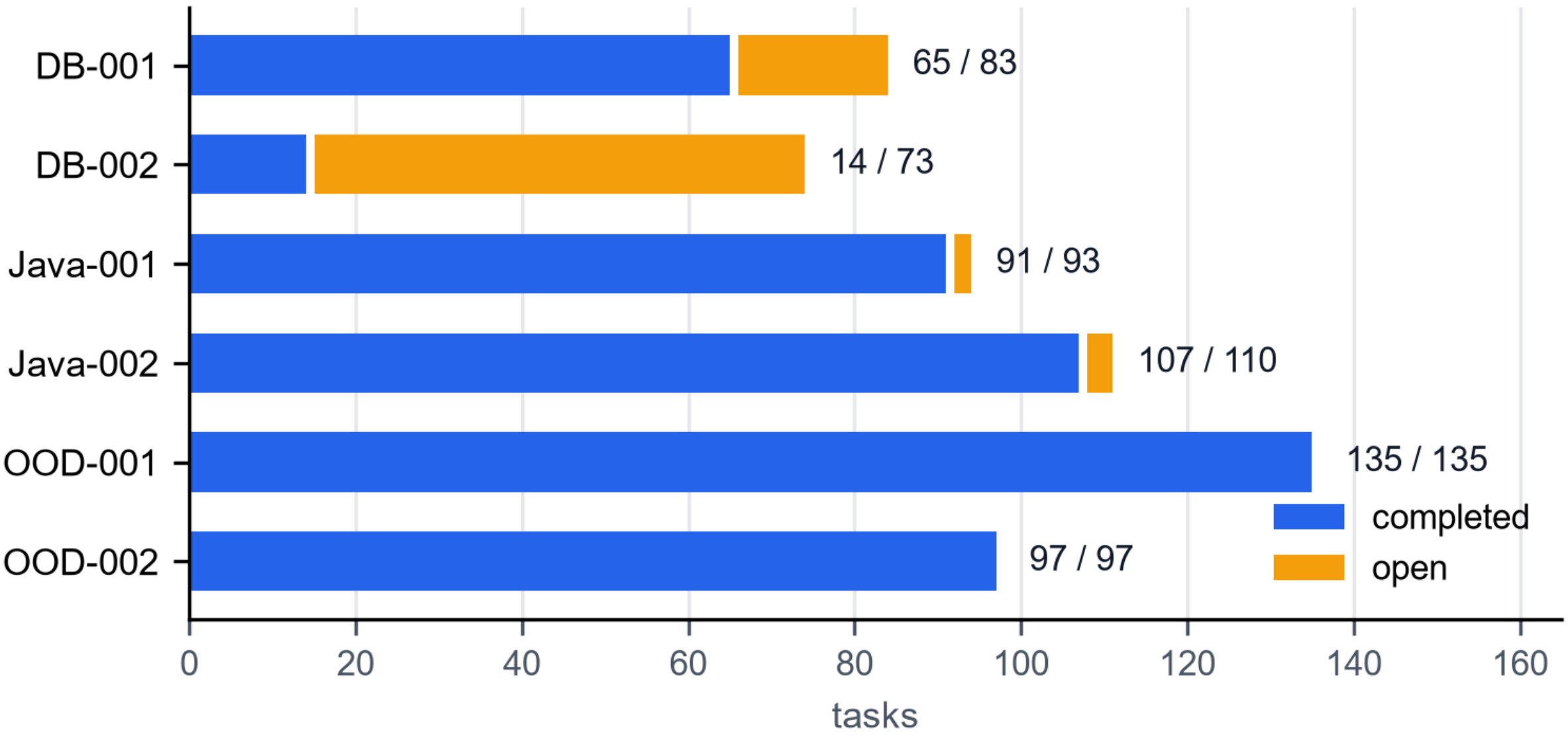

**Fig. 5.** Completed and open tasks in the six editions

*Volume and completion.* The six specifications contain 36 educational needs, 203 implementation requirements, and 128 conformance criteria, on average 5.6 requirements and 3.6 criteria per need. They were decomposed into 591 tasks, of which 509 (86%) are marked as completed; of the 310 items of the six cumulative checklists, 281 (91%) are checked. The editions left 128 review records, 15 of them records of approval by the teacher, and logs of writes to the external system. The three registries list 66 artifacts: 35, 13, and 18. The course plugins contain 13 skills for checking student reports (five, three, and five).

*Where the work stopped.* The 82 open tasks are not distributed evenly, and their distribution is the main observation with respect to RQ3. Fifty-nine belong to edition DB-002, which stopped after 14 preparatory tasks because three decisions are reserved for the teacher: the redistribution of released lecture hours, the composition of the individual assignment, and the fate of already published artifacts of the previous edition. Eighteen belong to DB-001 and consist of bringing lectures to the criteria of an approved reference lecture and of a publication that requires explicit consent. The remaining five require an action in the real environment: passing the full submission process on a training repository, piloting a report-checking skill on a real report, and submitting the syllabus to the document flow of the institution. No task that only an authorized person can perform was marked as completed by the agent. Consistently with the readiness rule, 13 artifacts of DB-001 are registered with the status of published but incomplete and not as finished.

*Discrepancies revealed by the profile.* In edition OOD-001 the agent built the Educational Component Profile from the educational programme, the syllabus of the previous year, and the syllabus template, and compared a previously updated kit of materials with it. The resulting register contains 48 discrepancies in eight groups (Table 11). Seven concern the normative profile itself: the updated syllabus stated another specialty and level of education, 4 credits and 120 hours instead of 3 credits and 90 hours fixed by the programme, and another form of final control. Four concern learning outcomes: the list of programme outcomes was replaced by eight authorial formulations, which by their nature are detailed component outcomes. Two contradictions had been inherited from the approved kit of the previous year, in which the syllabus and the guidelines stated different maximum points for a practical work. Twelve discrepancies were closed by recorded decisions of the teacher, 30 were converted into tasks, four were corrected at once, and one was accepted as a deliberate deviation. The edition also recorded 13 named gaps with owners, such as the text of the institutional policy on AI use.

**Table 11.** Discrepancies between an updated course kit and authoritative sources found in edition OOD-001

| Group | Number | Examples |
| --- | --- | --- |
| Normative profile | 7 | Specialty, level, year and semester, credits (4 instead of 3), hours (120 instead of 90), form of control |
| Learning outcomes and competences | 4 | Programme outcomes absent; authorial outcomes presented as the outcomes of a normative document |
| Syllabus template of the institution | 8 | No LMS page, communication channels, grading scale, assessment criteria per type of work |
| Assessment system | 6 | Points per practical work; module tests and individual assignment missing; two contradictions inherited from the previous year |
| Style and completeness of materials | 8 | -- |
| Subject accuracy and sources | 9 | -- |
| Assignments and personal data; currency of links | 6 | -- |
| Total | 48 | 12 closed by decisions of the teacher, 30 converted into tasks, 4 corrected, 1 accepted, 1 other |

*Closing the gap after execution.* In the same edition the teacher noticed after execution that only two lectures and no assignment variants were visible. The comparison of the state of implementation with the specification, plan, and alignment matrix appended a convergence phase of 12 tasks, seven for missing and five for partially delivered results, and three further phases followed from decisions of the teacher. The case confirms that a report of completion by the agent is not evidence of readiness and that a separate step that re-reads the result against the specification is necessary.

*Uneven adoption of the elements of the approach.* The use also shows which elements were not applied consistently. A constitution exists in one of the three repositories. Detailed component outcomes with identifiers appear in two of the six specifications, and recorded clarification sessions in one (five sessions with 18 answers). An explicit artifact type and executor are written in 66 tasks. The three registries use three different vocabularies: 19 type values and 16 status values in the first course, the type list of the bundled template in the second, and the routing types with three statuses in the third; dependencies between artifacts are recorded for six of the 66 artifacts. In the first course the registry was last verified on 26 August, whereas presentations in the folder of the course were modified until 11 November, so later edits by the teacher are not reflected in it. These observations agree with the inspection in Section 8.3: where the tool gives a template without a fixed vocabulary or leaves a step optional, practice diverges.

*Limits of this evidence.* The analysis is retrospective and structural. It counts what was specified, done, and recorded and does not measure the quality of the resulting materials, the time of the teacher, or the difference from work without the approach. Counts of completed tasks rely on marks made during the work. The use of the report-checking skills in grading was not analyzed, because this would require the works and grades of students.

### *8.5 Planned controlled evaluation*

The next stage follows guidelines for case study research [28] and adds what the retrospective analysis cannot give. For one edition per course the time of the teacher and the number of corrections after review will be recorded. One end-to-end change scenario will be executed: a change of a normative or programme requirement, impact analysis, a new edition, update of dependent documents, consistency check, and publication of a new version. Preservation of the authorial vision will be assessed at different depths of integration. For assessment support a disagreement scenario will be tested, in which the agent produces a plausible but wrong or over-formalized recommendation and the teacher must have sufficient evidence, competence, and technical means to detect and override it. The same fixtures will be run by different agents to assess the portability of skills. The planned observations are the share of profile characteristics resolved from sources without a question, the number of contradictions and gaps found before planning, the share of tasks with an unambiguous artifact type, the number of residual tasks appended per edition, and the time of the teacher per edition.

## 9 Discussion and limitations

The main result is that specification-driven development can be mapped onto the educational component, but not by renaming. The process skeleton is domain-neutral. What had to be redesigned is everything that expresses what is specified, on whose authority, and who decides. In software the specification is the top of the hierarchy of intent; in education it is a managed projection that sits below official documents and beside the syllabus. This inversion explains most design decisions: the absence of a monolithic specification of a course, the prohibition of guessing normative values, the separation of inherited and defined learning outcomes, and decision points reserved for a person.

With respect to RQ2, the skills model gives a criterion for the set of skills that is neither one universal command nor one skill per document. Specialization follows differences in readiness criteria, and everything else is context. The six specializations are a hypothesis supported by the internal consistency of their requirements and remain to be tested against artifact types that were not considered, for example materials of practical training outside the classroom.

With respect to RQ3, governance is built into the artifacts that the agent reads at every step and not into a separate policy document: authority and gaps are recorded in the specification, decision points in the tasks, provenance in the registry. This is compliance by design, and its strength depends on the agent actually following instructions, which natural-language skills cannot guarantee. The inspection in Section 8.3 shows that such instructions can also contradict one another.

The use on three courses adds an empirical observation to these answers. The mechanisms that are enforced by the structure of the artifacts worked as intended: tasks reserved for a person stayed open, incomplete artifacts were registered as incomplete, and the profile exposed normative errors in a kit that looked finished. The mechanisms that depend on discipline were applied unevenly: the constitution, detailed outcomes, recorded clarification, and a uniform registry vocabulary. The direction of improvement is therefore to move such elements from recommendations into prerequisite checks and fixed schemas.

**Limitations.** The evidence of use is retrospective and structural: three courses of one college, six editions, and one author, who is also the developer of the tool. The quality of the produced materials was not assessed independently, the time of the teacher was not measured, and no controlled comparison with unassisted or ad hoc AI-assisted work has been made; the hypothesis that the approach reduces the workload of a teacher is untested. The approach presupposes considerable technical competence of the teacher; without institutional support this limits adoption, and simplification of the tooling is a condition for wider use. Normative terminology and mandatory documents differ between levels of education, institutions, and countries; the Ukrainian legal context was used, and transfer to another jurisdiction requires a regulatory profile on top of the universal core. The relation to the EU AI Act is conceptual and not a legal determination. Capabilities and licensing of agent products change quickly, so the reference configuration is time-bound. Finally, the work concerns the authoring and maintenance of a component; it establishes neither improved learning outcomes nor a procedure for automated assessment of students.

## 10 Conclusions

An approach to the integration of AI agents into the life cycle of an educational component has been proposed, based on a mapping of specification-driven development onto that life cycle.

In answer to the first research question RQ1, the process chain from specification to tasks transfers unchanged; the vocabulary of needs, requirements, acceptance, and unit of work requires adaptation into the educational need, implementation requirements, conformance criteria, and the edition; and the domain adds a normative hierarchy, two levels of learning outcomes, the Educational Component Profile, systems of record outside the repository, and reserved human decisions.

In answer to the second research question RQ2, a skills model with infrastructure, methodological, subject-area, and combined skills and a granularity rule yields nine life cycle skills and six specializations of development by pedagogical function, implemented in the edu-spec plugin of 15 skills.

In answer to the third research question, governance is achieved by normative primacy, preservation of the authorial vision, a chosen depth of integration, proportional human oversight, and provenance recorded in artifacts that the agent uses.

In use on three courses, six editions with 36 educational needs, 203 requirements, and 128 conformance criteria were carried out; 509 of 591 tasks were completed, and the open tasks concentrated at decisions and actions reserved for the teacher. Profile-driven analysis exposed 48 discrepancies of one course kit with authoritative sources, including errors in credits, hours, and the form of control, and the inspection of the implementation showed where software assumptions persist after adaptation. Elements of the approach that are not enforced by a schema or a prerequisite were adopted unevenly. Further work includes correction of the discrepancies found, a fixed registry schema and stricter prerequisites, a regulatory profile for the European context, integration of the LMS in runtime mode, and the controlled evaluation defined in Section 8.5.

## Funding

This research received no specific external funding.

## Competing interests

The author is the developer of the edu-spec concept and plugin described in this paper. The author declares no other financial or non-financial competing interests.

## Data and code availability

The edu-spec plugin is kept in a GitHub repository that is public at the time of writing.

The repositories of the three courses analyzed in Section 8.4: are private; the script that extracts the reported counts and its output are available from the author.

No personal data of students were used: gradebooks and submitted works were not opened.

## Use of generative artificial intelligence

OpenAI Codex was used in the development of the concept document and of an earlier draft of the manuscript. The editions analyzed in Section 8.4 were themselves carried out with AI agents, which is the subject of the study. Claude (Anthropic) was used to inspect the plugin files against the concept (Section 8.3), to extract and summarize the counts from the course repositories (Section 8.4), to restructure and draft the text of this version, and to prepare the figures. The author verified the content, the findings of the inspection, and the references and takes full responsibility for the paper.